\documentclass[10pt,twocolumn,letterpaper]{article}

\usepackage[pagenumbers]{cvpr} % To force page numbers, e.g. for an arXiv version

\usepackage{multirow}
\usepackage{tabularx}
\usepackage{colortbl}
\usepackage{makecell}
\usepackage{pifont}
\definecolor{oursbg}{RGB}{232,241,251}   % light blue row for Ours
\definecolor{phgray}{gray}{0.6}
\newcommand{\cmark}{\ding{51}}
\newcommand{\xmark}{\ding{55}}
\newcommand{\best}[1]{\textbf{#1}}
\newcommand{\second}[1]{\underline{#1}}
\newcommand{\oursrow}{\rowcolor{oursbg}}
\newcommand{\oursname}[1]{\cellcolor{white}#1}   % method-name cell of an Ours row stays uncoloured
\newcommand{\grp}[2]{\multicolumn{#1}{l}{\textit{#2}}}  % row-group label
\newcommand{\ape}{APE\xspace}

\newcommand{\sname}{APE\xspace}

\usepackage{placeins}
\usepackage{tcolorbox}
\tcbuselibrary{listings,breakable}

\newtcblisting{promptbox}[1]{
  title={#1},
  listing only,
  breakable,
  colback=gray!4,
  colframe=gray!45,
  colbacktitle=gray!12,
  coltitle=black,
  boxrule=0.4pt,
  arc=1mm,
  listing options={
    basicstyle=\fontencoding{T1}\ttfamily\small,
    breaklines=true,
    breakatwhitespace=true,
    aboveskip=0pt,
    belowskip=0pt,
    upquote=true,
    columns=fullflexible,
    keepspaces=true,
    showstringspaces=false,
    moredelim={[is][\color{blue}]{<<}{>>}}
  }
}
\usepackage{multibib}
\makeatletter
\let\ape@savedLN\@LN\def\@LN#1#2{}
\let\ape@savedbibcite\bibcite
\gdef\ape@Skeys{}
\def\bibcite#1#2{\global\@namedef{bS@#1}{#2}\g@addto@macro\ape@Skeys{\ape@useS{#1}}}
\newcites{S}{References}
\let\bibcite\ape@savedbibcite
\let\@LN\ape@savedLN
\def\ape@useS#1{\global\expandafter\let\csname b@#1\expandafter\endcsname\csname bS@#1\endcsname}
\newcommand{\useSuppCitations}{\ape@Skeys}
\makeatother
\usepackage{etoolbox}
\robustify\citeS

\definecolor{cvprblue}{rgb}{0.21,0.49,0.74}
\usepackage[pagebackref,breaklinks,colorlinks,allcolors=cvprblue]{hyperref}

\def\confName{CVPR}
\def\confYear{2027}

\title{Agentic Progress Estimation for Robotic Tasks}

\author{
Minha Lee\textsuperscript{1} \quad
Jonghoon Lee\textsuperscript{1} \quad
Byungwoo Jeon\textsuperscript{1} \quad
Seong Hyeon Park\textsuperscript{2}\footnotemark[2] \quad
Jinwoo Shin\textsuperscript{1,3}\footnotemark[2]\\[0.5em]
\textsuperscript{1}KAIST \qquad
\textsuperscript{2}Ajou University \qquad
\textsuperscript{3}RLWRLD\\
{\tt\small \{mlnha, jinwoos\}@kaist.ac.kr}
}

\newsavebox{\APETeaserBox}
\newlength{\APETeaserUsed}
\providecommand{\APETeaserHeight}{0pt}
\begin{document}
\twocolumn[{%
\renewcommand\twocolumn[1][]{#1}%
\maketitle
\vspace{-26pt}
\begin{center}
  \captionsetup{type=figure}
  \sbox{\APETeaserBox}{\includegraphics[width=0.735\textwidth]{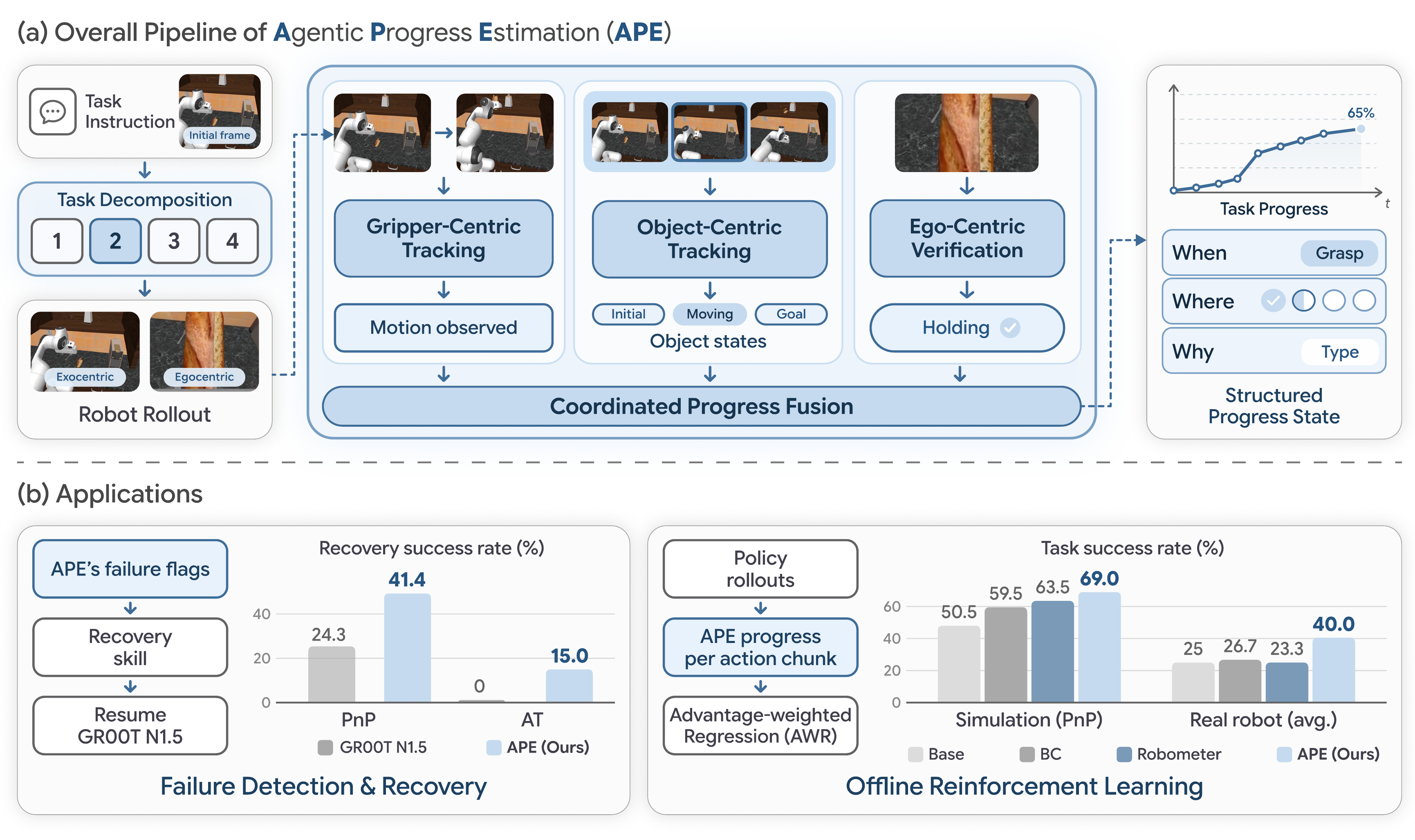}}
  \ifdim\APETeaserHeight>0pt
    \sbox{\APETeaserBox}{\includegraphics[height=\APETeaserHeight,width=\textwidth,keepaspectratio]{images/teaser.pdf}}
  \fi
  \global\APETeaserUsed=\dimexpr\ht\APETeaserBox+\dp\APETeaserBox\relax
  \usebox{\APETeaserBox}
  \captionof{figure}{\textbf{Overview of \sname{} and its use.} (a) Specialized agents track gripper motion, object states, and physical contact, and their evidence is fused into a structured progress state. (b) This state enables failure detection, recovery, and offline reinforcement learning.}
  \label{fig:teaser}
\end{center}
}]
{\renewcommand{\thefootnote}{\fnsymbol{footnote}}
\footnotetext[2]{Equal advising.}}
\begin{abstract}
Robot foundation models have achieved remarkable progress in robotic manipulation, yet they often do not verify whether their actions produce the intended effects. Agentic harnesses address this by monitoring execution with an external progress estimator and intervening upon failure. However, existing estimators infer progress from the overall appearance of the scene, which makes them unreliable when an action fails, and reduce it to a single scalar that cannot help the harness diagnose when, why, and where to resume. 
To address these limitations, we propose \textbf{Agentic Progress Estimation (\sname{})}, a novel framework that estimates progress more accurately and extends it to a structured progress state capturing failure timing (When), type (Why), and re-entry point (Where). Our key insight is that accurate progress estimation requires verifying the physical effects of robot motion from multiple specialized perspectives, and deviations from the expected effects provide the diagnosis. Specifically, we introduce three agents, built on off-the-shelf vision-language models (VLMs), that track gripper motion, object states, and physical contact. APE then coordinates these agents and fuses their evidence, grounding both progress and diagnosis rather than merely predicting them from fragmentary observations. In our experiments on RoboCasa365, APE demonstrates significant improvements in failure diagnosis and recovery, such as up to 28.5 points in diagnosis F1 over the strongest baseline and a relative improvement of 70\% in the success rate of a recent robot foundation model without any training. Furthermore, we show that APE can even curate a policy's own rollouts for training by weighting each segment with its progress gain, boosting the success rate by 37\% in simulation and 60\% on a real robot. Project page: \url{https://mlnha.github.io/agentic-progress-estimation/}
\par\xdef\AbsRoomLeft{\the\dimexpr\pagegoal-\pagetotal\relax}%
\makeatletter
\begingroup
  \dimen@=\dimexpr\pagegoal-\pagetotal\relax
  \@tempdima=\APETeaserUsed
  \ifnum\c@page=1\relax
    \ifdim\dimen@<0pt
      \advance\@tempdima by -8pt
    \else\ifdim\dimen@>9pt
      \advance\dimen@ by -5pt
      \divide\dimen@ by 2
      \advance\@tempdima by \dimen@
    \fi\fi
  \else
    \advance\@tempdima by -12pt
  \fi
  \typeout{APE teaser: used=\the\APETeaserUsed, remaining=\the\dimexpr\pagegoal-\pagetotal\relax, next=\the\@tempdima, page=\thepage}
  \immediate\write\@auxout{\string\gdef\string\APETeaserHeight{\the\@tempdima}}
\endgroup
\makeatother
\end{abstract}
\ifdim\AbsRoomLeft<12pt
  \vspace*{-12pt}\newpage
\else
  \clearpage
\fi
    
\section{Introduction}
\label{sec:intro}

Robot foundation models have substantially advanced robotic manipulation~\cite{nvidia2025gr00tn1openfoundation, kim2024openvlaopensourcevisionlanguageactionmodel, intelligence2025pi05visionlanguageactionmodelopenworld, kim2026rldx1technicalreport, intelligence2025pi06vlalearnsexperience}. However, they are typically executed without an explicit mechanism for assessing whether each action brings the task closer to completion. To make execution more reliable, recent approaches augment these models with agentic harnesses, which track task progress with an external estimator and intervene through recovery or replanning upon a detected execution failure~\cite{ding2026zettazetaefficientclosedloop,gao2026hexashelluniversalharnessrobot,lin2026fastharnessexperiencedrivenreviewscheduling,wang2026harnesspaievolvingharnessphysical}.

Effective intervention requires both an accurate estimate of how far the task has progressed and a diagnosis of when and why execution failed and where to resume. However, existing progress estimators~\cite{liang2026robometerscalinggeneralpurposerobotic, ma2024visionlanguagemodelsincontext, zhang2025rewind, schroeder2026soler1videolanguagereasoningsole} fall short in two respects. First, they infer progress from the overall appearance of the scene, which becomes unreliable once an action fails. After an empty grasp, for example, the gripper may still move toward the goal as if carrying the object, so the estimated progress keeps increasing. Second, they reduce progress to a single scalar, which leaves the failure type and re-entry point unspecified.

Such information has been sought separately through failure diagnosis, which directly queries vision-language models (VLMs) about the execution but neither tracks progress nor provides a structured diagnosis of when and why a failure occurred and where to resume~\cite{duan2024ahavisionlanguagemodeldetectingreasoning, ye2026robofaccomprehensiveframeworkrobotic, liu2023reflectsummarizingrobotexperiences, zeng2026diagnosecorrectlearnmanipulation}, and through progress estimation, which predicts the current stage or subtask but still leaves the failure type and re-entry point unspecified~\cite{schroeder2025roverrecursivereasoningvideos, zhang2026recurrentreasoningvisionlanguagemodels}. Yet all of these aspects are grounded in the same evidence of how the task has progressed, and estimating them independently may yield inconsistent assessments of the same execution.

Our key insight is that a manipulation task progresses through the physical effects of robot motion, such as
contacting the target and changing its state. Accurate progress estimation therefore requires verifying these effects from multiple specialized perspectives. The same verification also provides the diagnosis, so progress and diagnosis can be estimated from the same evidence. For example, if the gripper closes without engaging the target, the missing engagement indicates a grasp failure at that moment, which calls for regrasping. We thus extend progress estimation beyond a single scalar to a \emph{structured progress state} that comprises the progress of each subtask together with the failure timing (When), type (Why), and re-entry point (Where).

Estimating this state involves identifying the current subtask, tracking object-state changes, and verifying the outcome of actions. These assessments rely on different parts of the observed execution, and their conclusions can disagree. This calls for coordinated reasoning rather than a single judgment of the scene. Learning these assessments, however, is non-trivial, as it typically requires large-scale robot trajectories labeled with subtask boundaries, object states, or failure events~\cite{liang2026robometerscalinggeneralpurposerobotic, chen2026sarmstageawarerewardmodeling, feng2026procvlmlearningproceduregroundedprogress, duan2024ahavisionlanguagemodeldetectingreasoning, ye2026robofaccomprehensiveframeworkrobotic}. Meanwhile, recent advances in VLMs have made each of them feasible without such training, as they can directly answer open-ended questions about the visual outcome of each executed robot action~\cite{ma2024visionlanguagemodelsincontext, schroeder2025roverrecursivereasoningvideos, hu2026arsagenticrewardrobot, zhou2025codeasmonitorconstraintawarevisualprogramming}. \mbox{This motivates} an \emph{agentic approach}, in which specialized VLM agents each take on one of these assessments and their evidence is coordinated into a consistent progress state.

Specifically, we introduce \textbf{APE} (\underline{A}gentic \underline{P}rogress \underline{E}stimation), an agentic framework built on off-the-shelf VLMs. Before execution, APE decomposes the task into subtasks and specifies their expected object states from the instruction and the initial frame. During execution, three specialized agents gather the evidence. Gripper-Centric Tracking (GCT) follows the gripper's motion to estimate the active subtask and its within-subtask progress, Object-Centric Tracking (OCT) determines which expected state the target has reached, and Ego-Centric Verification, invoked only when engagement evidence is needed, checks from the wrist camera whether the gripper physically engages the target. APE coordinates them through constraint-based fusion, in which OCT defines a feasible progress interval, Ego-Centric Verification refines it with engagement evidence, and GCT's estimate is clipped into the refined interval. Progress thus advances only as far as the observed effects support. When the tracked evidence contradicts the expected effects, APE raises an alarm and reports the failure timing, type, and re-entry point.

We evaluate APE mainly with GR00T N1.5~\cite{nvidia2025gr00tn1openfoundation} on RoboCasa365~\cite{nasiriany2026robocasa365largescalesimulationframework}. APE achieves the highest F1 in diagnosing failures (When, Why, and Where) on both evaluated tasks, exceeding the strongest baseline by up to 28.5 points. When its diagnoses trigger a library of recovery skills, APE raises the success rate of GR00T N1.5 from 24.3\% to 41.4\% without any training. Furthermore, APE's progress can serve as the value function for offline reinforcement learning with advantage-weighted regression~\cite{peng2019advantageweightedregressionsimplescalable}, weighting each action chunk of a policy's own rollouts by its progress gain. This improves the success rate of GR00T N1.5 from 50.5\% to 69.0\% in simulation and from 25.0\% to 40.0\% on a real robot, outperforming behavior cloning and weighting by a trained progress estimator. Our analysis further shows that APE estimates progress more accurately than both trained progress estimators and VLM-based baselines.

\section{Related Work}
\label{sec:related_works}
\subsection{Task Progress Estimation}
Task progress estimation has been explored through both learned progress representations and training-free reasoning with pretrained VLMs. Learning-based methods estimate progress from robotic trajectories~\cite{liang2026robometerscalinggeneralpurposerobotic} or incorporate structured task representations, including stage-aware modeling, procedure grounding, and recurrent subtask reasoning~\cite{chen2026sarmstageawarerewardmodeling,feng2026procvlmlearningproceduregroundedprogress,zhang2026recurrentreasoningvisionlanguagemodels}. These methods demonstrate the effectiveness of learned progress representations but require varying forms of training data or supervision.

In contrast, training-free approaches leverage pretrained VLMs to estimate task progress through temporal reasoning, recursive video decomposition, and event-level verification~\cite{ma2024visionlanguagemodelsincontext,schroeder2025roverrecursivereasoningvideos,hu2026arsagenticrewardrobot}. Despite these advances, accurately relating apparent visual progress to actual physical task completion remains challenging. APE addresses this challenge by grounding continuous progress estimation in complementary execution evidence, while also providing structured progress information.

\subsection{Failure Understanding during Robot Execution}
Prior work has investigated different aspects of robotic execution failures, including failure detection, temporal localization, and causal diagnosis. VLM-based approaches detect execution failures or monitor task progress~\cite{duan2024ahavisionlanguagemodeldetectingreasoning,wang2026sentinelfailuredrivenreinforcementlearning}, while other methods identify failed steps and reason about their causes~\cite{liu2023reflectsummarizingrobotexperiences,ye2026robofaccomprehensiveframeworkrobotic,zeng2026diagnosecorrectlearnmanipulation,dong2026protracerproprioceptionguidedfailurediagnosis}. Several of these approaches jointly address multiple aspects of failure understanding, but primarily focus on failure analysis rather than continuous task progress estimation.

Failure-related information has also been used to guide replanning and corrective execution~\cite{guo2024doremigroundinglanguagemodel,ma2026cyclevlaproactiveselfcorrectingvisionlanguageaction}. ACRO~\cite{lee2026acroactorcriticrolloutorchestration} further employs a learned critic to determine when to intervene and where to resume policy execution. While prior studies have explored multiple aspects of failure understanding, they generally treat failure understanding separately from continuous task progress estimation. In contrast, APE primarily focuses on accurate task progress estimation, while also deriving failure-related information from the same execution evidence, which can further support downstream recovery.

\subsection{Agentic Frameworks for Robot Execution}
Recent studies have explored external execution harnesses and agentic frameworks to improve the reliability of robotic policies. Code-based approaches generate executable programs for robot control~\cite{liang2023codepolicieslanguagemodel, fu2026capxframeworkbenchmarkingimproving}, while execution harnesses provide external orchestration and feedback mechanisms for robotic agents~\cite{gao2026hexashelluniversalharnessrobot,ding2026zettazetaefficientclosedloop,wang2026harnesspaievolvingharnessphysical,lin2026fastharnessexperiencedrivenreviewscheduling}.

Other approaches augment robot execution with monitoring and corrective mechanisms, including feedback-driven replanning~\cite{guo2024doremigroundinglanguagemodel}, constraint-based monitoring~\cite{zhou2025codeasmonitorconstraintawarevisualprogramming}, and runtime verification of visual-action consistency or execution deviations~\cite{song2026vla}. Agentic systems further employ cross-agent verification to assess task progress and execution outcomes~\cite{hu2026arsagenticrewardrobot}. While these frameworks demonstrate the benefits of external reasoning and execution verification, combining multiple sources of evidence does not necessarily ensure a consistent understanding of task advancement. In contrast, APE explicitly coordinates complementary execution evidence for accurate task progress estimation.

\subsection{Offline Reinforcement Learning}
Advantage-weighted imitation improves a policy from its own data by reweighting the imitation loss with rewards or advantages~\cite{peng2019advantageweightedregressionsimplescalable,strupl2022rewardweightedregressionconvergesglobal, nair2021awacacceleratingonlinereinforcement}. In long-horizon manipulation, where success signals are sparse, recent work derives these signals from a learned progress function. Some methods train general-purpose progress or reward models on large-scale robot data or human annotations~\cite{liang2026robometerscalinggeneralpurposerobotic, leng2026flora}, while others learn value functions or critics that guide policy improvement through advantages~\cite{intelligence2025pi06vlalearnsexperience, anonymous2026wcm}. Such signals have also been used to weight behavior cloning~\cite{chen2026sarmstageawarerewardmodeling,mao2026armadvantagerewardmodeling} and to drive policy self-improvement~\cite{chen2026sarm2, zhang2025rewind}.
These progress functions are trained on large-scale robot data, human annotations, or task demonstrations, which can be costly to collect for new tasks and embodiments. Training-free VLM-based estimators~\cite{ma2024visionlanguagemodelsincontext,schroeder2025roverrecursivereasoningvideos} avoid this cost, but they judge progress from the overall appearance of the scene and may credit action chunks that only appear to advance the task. For weighted imitation, such errors are particularly harmful, as chunks that undo or fail to make progress should receive little or no weight. In contrast, APE provides progress estimates without task-specific training, which serve directly as the value function for advantage-weighted reinforcement learning.
\section{Method}
\begin{figure}[t]
  \centering
  \includegraphics[width=1.0\linewidth]{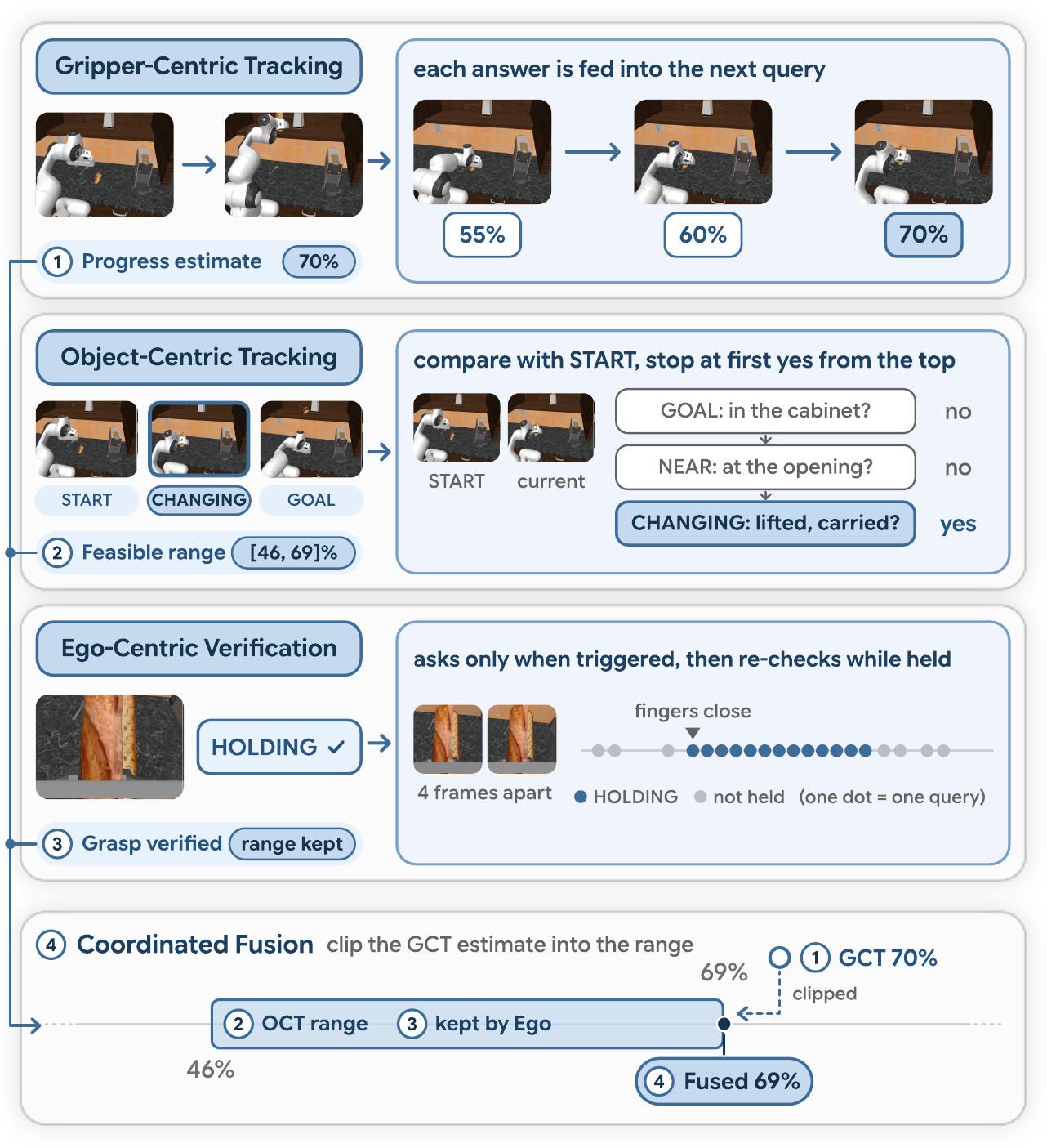}
  \caption{\textbf{Multi-perspective progress tracking and fusion at one decision step.} APE estimates the progress of the active subtask with three VLM agents and fuses their outputs. \ding{172}~Gripper-Centric Tracking gives a continuous within-subtask progress (70\%). \ding{173}~Object-Centric Tracking identifies the current object state, CHANGING, which bounds the progress to [46, 69]\%. \ding{174}~Ego-Centric Verification confirms that the gripper is engaged with the object, so the interval is kept. \ding{175}~Coordinated fusion clips the GCT estimate into this interval, giving 69\%.}
  \label{fig:method}
\end{figure}

APE is a training-free agentic framework that infers a structured progress state from visual observations during task execution. Three agents track the execution from gripper-centric, object-centric, and egocentric perspectives (Sec.~\ref{sec:tracking} and Fig.~\ref{fig:method}), and their outputs are combined through coordinated fusion rules into the structured progress state (Sec.~\ref{sec:fusion}). We use APE's structured progress state for applications including failure detection and recovery, and offline reinforcement learning (Sec.~\ref{sec:applications}).

\subsection{Problem Setup}
\label{sec:problem_setup}
Given a task instruction and video observations up to timestep $t$ from fixed exocentric cameras and a wrist camera, APE estimates task progress without access to robot actions, proprioception, or simulation states. APE decomposes the task into $N$ subtasks and represents its progress as a structured state $S_t$ comprising four components:
\begin{equation}
    S_t = (\mathbf{p}_t, \tau_t, d_t, r_t),
\end{equation}
where $\mathbf{p}_t = [p_{t,1}, \ldots, p_{t,N}]$ represents the scalar progress of each subtask on a 0--100 scale, from which the overall task progress $P_t$ (Eq.~\ref{eq:task_progress}) follows. When a failure is detected, $\tau_t$ and $d_t$ give its timing (When) and type (Why), and $r_t$ indicates the re-entry point within the failed subtask (Where).

\subsection{Multi-perspective Progress Tracking}
\label{sec:tracking}
\paragraph{Pre-execution planning.}
\label{sec:decomposition}
Prior to execution, APE decomposes the task into an ordered sequence of $N$ subtasks based on the task instruction and the initial frame. For each subtask $i$, it defines a sequence of expected object states $m_{i,k}$, each paired with the subtask progress at which it is reached. Each pair of consecutive object states defines a progress interval within the subtask. At this stage, APE also selects the exocentric views best suited to tracking the gripper and the target of each subtask.

\paragraph{Gripper-Centric Tracking (GCT).}
At each decision step, the GCT agent receives the initial, previous, and current frames from the camera selected for gripper tracking, along with its previous estimate and the current wrist frame. Using this temporal context, GCT tracks the gripper's motion and interactions to estimate the active subtask and its continuous within-subtask progress $\hat{p}_t^{\mathrm{GCT}}$. When the active subtask deviates from the planned order, APE reorders the remaining subtasks.

\paragraph{Object-Centric Tracking (OCT).}
For each subtask $i$, the OCT agent compares the initial and current frames from the camera selected for its target. It checks the expected states $m_{i,k}$ top-down, from the goal state to the initial state, and selects the first that is satisfied. Because each check relies only on these two frames rather than on previous estimates, OCT can detect regressions in task progress. However, an intermediate state does not always reflect valid progress, as a dropped object may still appear in a mid-transfer location. In such states, OCT additionally checks for anomalies such as drops and, if one is confirmed, resets its estimate to the initial state.

\paragraph{Ego-Centric Verification.}
Given the previous and current wrist frames, the Ego-Centric Verification agent checks whether the gripper--object interaction expected in the active subtask is actually taking place, \eg, whether the target object is physically engaged with the gripper. This verification step is invoked only when engagement evidence is required.

\subsection {Coordinated Progress Fusion}
\label{sec:fusion}
\paragraph{Subtask progress fusion.}
Instead of simply aggregating agent outputs, APE assigns each agent a distinct role in fusion (Fig.~\ref{fig:method}, \ding{175}). OCT establishes the feasible progress interval and verifies completion, Ego-Centric Verification refines this interval with physical engagement evidence, and GCT provides a continuous progress estimate that is clipped into the refined interval.

APE first post-processes the raw OCT estimates with asymmetric temporal hysteresis. A transition to a more advanced state is accepted immediately, whereas a transition to a less advanced state requires $h$ consecutive OCT estimates, which suppresses transient false regressions. From the post-processed state, APE obtains the feasible progress interval of each subtask, with the upper bound capped at $90$ to reserve full progress for separately verified completion.

APE then refines this interval with Ego-Centric Verification, which provides evidence of whether the gripper is actually engaged with the target. If engagement has been confirmed within the most recent $w$ decision steps, the interval is preserved. Otherwise, the interval is adjusted according to the object state. If the target is reported to remain in its initial state, the upper bound is lowered to a contact threshold, the progress at which physical contact is expected, since the gripper can at most be approaching the target. If the target is reported to have moved, the lower bound is relaxed to $0$, since this report is not supported by engagement and the target may not actually be moving with the gripper.

Denoting the resulting interval by $[L_{t,i}, U_{t,i}]$, APE computes the progress of the active subtask $i$ by clipping GCT's estimate:
\begin{equation}
p_{t,i} =
\operatorname{clip}\left(
\hat{p}_t^{\mathrm{GCT}},
L_{t,i},
U_{t,i}
\right).
\label{eq:progress_fusion}
\end{equation}

\paragraph{Subtask completion and task progress.}
Subtask completion is determined from the raw OCT estimates rather than the post-processed state. Since this post-processing accepts advances immediately, using it for completion would let a single false goal estimate complete a subtask prematurely. APE therefore marks a subtask complete when its goal state is reported in at least two of the three most recent OCT estimates. This check is repeated at every decision step, so a previously completed subtask can revert to incomplete if execution regresses.

Given the completion status of all subtasks, APE determines the active subtask as the one estimated by GCT if it is still incomplete, and as the first incomplete subtask otherwise. The active subtask then receives the clipped GCT estimate (Eq.~\ref{eq:progress_fusion}), completed subtasks receive full progress ($p_{t,i}=100$), and the remaining incomplete subtasks receive the lower bounds of their intervals ($p_{t,i} = L_{t,i}$), the minimum progress supported by the object-state evidence. Overall task progress is computed as the mean across all subtasks:
\begin{equation}
P_t = \frac{1}{N}\sum_{i=1}^{N}p_{t,i}.
\label{eq:task_progress}
\end{equation}

\begin{figure}[t]
  \centering
  \includegraphics[width=1.0\linewidth]{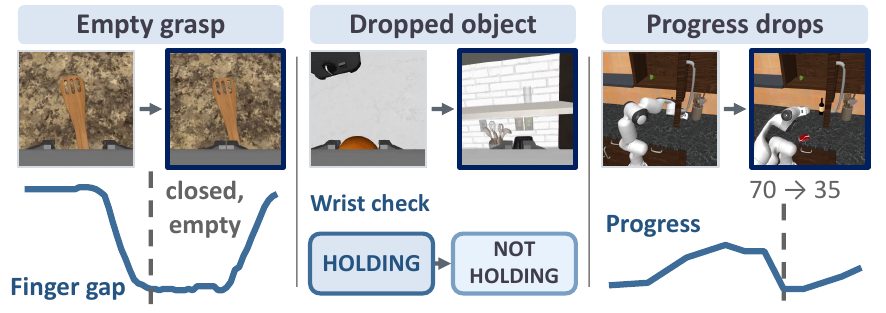}
  \caption{\textbf{Failure evidence collected during progress estimation.}
The signals that \sname{} gathers to estimate progress can also trigger failure alarms.
\textit{Left:} the fingers close with no object between them, indicating an empty grasp.
\textit{Middle:} Ego-Centric Verification changes from HOLDING to NOT HOLDING as the object slips out of the gripper.
\textit{Right:} the estimated progress drops sharply when the object falls back onto the counter.}
  \label{fig:failure_det}
\end{figure}

\begin{figure}[t]
  \centering
  \includegraphics[width=1.0\linewidth]{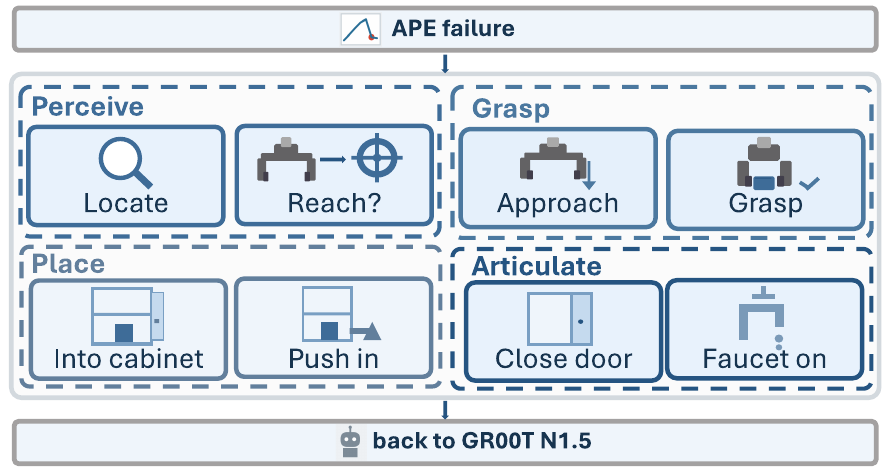}
  \caption{\textbf{Recovery skill library.} Given the failed subtask and target object from \sname{}, pre-defined skills perceive, grasp, and place the object or operate articulated parts, and then return control to the frozen policy.}
  \label{fig:recovery_skills}
\end{figure}

\subsection{Applications of APE}
\label{sec:applications}
The structured progress state $S_t$ supports two uses of APE, namely detecting and recovering from failures during execution, and offline reinforcement learning.

\paragraph{Failure detection.}
Failures during robot execution can be detected directly from the evidence that APE gathers for progress estimation. Specifically, APE raises a failure alarm when the Ego-Centric Verification agent reports that the gripper is not engaged with the target object as expected or when the estimated progress sharply regresses. \sname{} also detects empty grasps using the finger gap, which is measured directly from wrist images~(Fig.~\ref{fig:failure_det}). 
When an alarm is raised, APE reports the failure timing $\tau_t$ (When), the type $d_t$ (Why), and the re-entry point $r_t$ (Where).

\paragraph{Failure recovery.}
APE determines the recovery strategy from its structured progress state. If the target had been engaged before the failure, the failure is diagnosed as a drop and the re-entry point is set to re-approaching the object. Otherwise, it is diagnosed as a grasp failure, with regrasping as the re-entry point. From this re-entry point, the failed subtask is recovered with a library of pre-defined, rule-based skills for perception, grasping, placing, and articulation~(Fig.~\ref{fig:recovery_skills}). For example, after a failure in a pick-and-place subtask, the skills locate the object, approach and grasp it, and place it into the cabinet. Control then returns to the frozen policy.

\definecolor{posgreen}{RGB}{0, 153, 68}
\newcommand{\posdelta}[1]{\,{\scriptsize\textcolor{posgreen}{(#1)}}}

\begin{table*}[t]
\begin{minipage}[t]{\columnwidth}
\centering
\caption{\textbf{Failure detection.} F1 ($\times$100) for predicting \textit{when} a failure occurs, \textit{why} it occurred (failure type), and \textit{where} to re-enter, with GR00T N1.5 on PnP and AT. For \textit{why} and \textit{where}, an alarm counts as correct only if it also gives the correct answer.}
\label{tab:detection}
\setlength{\tabcolsep}{2.5pt}
\begin{tabularx}{\linewidth}{>{\raggedright\arraybackslash}X *{7}{c}}
\toprule
& \multicolumn{2}{c}{\textbf{When}} & \multicolumn{2}{c}{\textbf{Why}} & \multicolumn{2}{c}{\textbf{Where}} & \\
\cmidrule(lr){2-3} \cmidrule(lr){4-5} \cmidrule(lr){6-7}
\textbf{Method} & PnP & AT & PnP & AT & PnP & AT & \textbf{API} \\
\midrule
ACRO~\cite{lee2026acroactorcriticrolloutorchestration} & 35.3 & 5.4 & -- & -- & -- & -- & \xmark \\
VLA-Corrector~\cite{song2026vla} & \second{77.4} & \second{23.2} & 30.2 & \second{18.9} & 29.6 & \second{18.9} & \xmark \\
CycleVLA~\cite{ma2026cyclevlaproactiveselfcorrectingvisionlanguageaction} & 52.9 & 9.2 & 9.5 & 2.3 & 11.1 & 2.3 & \cmark \\
CaM~\cite{zhou2025codeasmonitorconstraintawarevisualprogramming} & 44.0 & 14.6 & 27.7 & 11.8 & 26.3 & 11.8 & \cmark \\
HarnessPAI~\cite{wang2026harnesspaievolvingharnessphysical} & 39.4 & 2.7 & 24.8 & 2.7 & 22.0 & 2.7 & \cmark \\
LLM-as-judge & 48.1 & 5.3 & \second{42.6} & 5.3 & \second{40.7} & 5.3 & \cmark \\
\midrule
\oursrow \oursname{\textbf{\ape (Ours)}} & \best{82.6} & \best{37.5} & \best{71.1} & \best{31.3} & \best{67.1} & \best{31.3} & \cmark \\
\bottomrule
\end{tabularx}
\end{minipage}\hfill
\begin{minipage}[t]{\columnwidth}
\centering
\caption{\textbf{Failure recovery.} End-to-end task success rate (\%) of GR00T N1.5 when each method intervenes upon failure. \textcolor{posgreen}{Green numbers} give the gain of APE over GR00T N1.5 alone in percentage points (pp).}
\label{tab:recovery}
\setlength{\tabcolsep}{4pt}
\begin{tabularx}{\linewidth}{>{\raggedright\arraybackslash}X *{3}{c}}
\toprule
\textbf{Method} & \textbf{PnP} & \textbf{AT} & \textbf{API} \\
\midrule
GR00T N1.5~\cite{nvidia2025gr00tn1openfoundation} & 24.3 & 0.0 & -- \\
\midrule
ACRO~\cite{lee2026acroactorcriticrolloutorchestration} & 28.6 & 5.0 & \xmark \\
VLA-Corrector~\cite{song2026vla} & 28.6 & \second{7.5} & \xmark \\
CycleVLA~\cite{ma2026cyclevlaproactiveselfcorrectingvisionlanguageaction} & \second{30.0} & 2.5 & \cmark \\
HarnessPAI~\cite{wang2026harnesspaievolvingharnessphysical} & 28.6 & 2.5 & \cmark \\
\midrule
\oursrow \oursname{\textbf{\ape (Ours)}} & \best{41.4}\posdelta{+17.1} & \best{15.0}\posdelta{+15.0} & \cmark \\
\bottomrule
\end{tabularx}
\end{minipage}
\end{table*}

\paragraph{Offline reinforcement learning.}
Beyond execution monitoring, APE's task progress can serve as a value function for offline reinforcement learning. When a policy is executed, some of its action chunks increase task progress (\eg, grasping or transporting the object), whereas others leave it unchanged (\eg, an empty grasp) or decrease it (\eg, dropping the object). 
Behavior cloning on these rollouts imitates all chunks with equal weight, including those that do not increase progress. 
We instead apply advantage-weighted regression (AWR)~\cite{peng2019advantageweightedregressionsimplescalable}, which weights the imitation loss of each action by a function of its advantage. Taking the task progress $P_t$ (Eq.~\ref{eq:task_progress}) as the value of the state at step $t$, we define the advantage of the action chunk executed from step $t$ as the progress it achieves, $A_t = (P_{t+H} - P_t)/100$, with chunk length $H$. Chunks that increase progress thus receive larger weights, while chunks that leave progress unchanged or decrease it receive reduced or zero weight. Given rollouts collected by a policy, we run APE on each rollout to obtain $P_t$ at every step and fine-tune the policy on its own rollouts with these weights, starting from the checkpoint that collected them (Sec.~\ref{sec:exp_policy}). APE thus serves as the value function without any task-specific training.

\section{Experiments}
\label{sec:experiments}
\newcommand{\pairedtable}[1]{%
  \begin{minipage}[t]{\columnwidth}
    \renewenvironment{table}[1][]{}{}%
    \input{#1}%
  \end{minipage}%
}
\begin{table*}[t]
  \begin{minipage}[t]{\columnwidth}
    \renewenvironment{table}[1][]{}{}%
    \begin{table}[t]
\centering
\caption{\textbf{Offline reinforcement learning.} Success rate (\%) of GR00T N1.5 fine-tuned with BC or progress-weighted AWR, in simulation and on a real Franka robot.}
\label{tab:policy_learning}
\setlength{\tabcolsep}{3pt}
\begin{tabularx}{\linewidth}{>{\raggedright\arraybackslash}X cccc}
\toprule
& & & \multicolumn{2}{c}{RA-BC~\cite{chen2026sarmstageawarerewardmodeling} w/} \\
\cmidrule(lr){4-5}
Task & \makecell[b]{Base\\Policy} & BC & Robometer~\cite{liang2026robometerscalinggeneralpurposerobotic} & \textbf{\ape (Ours)} \\
\midrule
\multicolumn{5}{l}{\textit{Simulation}} \\
\quad PnP & 50.5 & 59.5 & \second{63.5} & \cellcolor{oursbg}\best{69.0} \\
\midrule
\multicolumn{5}{l}{\textit{Real robot}} \\
\quad Doll & \second{13.3} & \second{13.3} & 10.0 & \cellcolor{oursbg}\best{30.0} \\
\quad Box & 36.7 & \second{40.0} & 36.7 & \cellcolor{oursbg}\best{50.0} \\
\midrule
\quad Avg. & 25.0 & \second{26.7} & 23.3 & \cellcolor{oursbg}\best{40.0} \\
\bottomrule
\end{tabularx}
\end{table}
  \end{minipage}%
\hfill
  \begin{minipage}[t]{\columnwidth}
    \renewenvironment{table}[1][]{}{}%
    \begin{table}[t]
\centering
\caption{\textbf{Progress estimation.} Mean absolute error (MAE) between estimated and ground-truth progress (0--100) in RoboCasa365. Causal methods use only the frames up to the current time.}
\label{tab:progress_estimation}
\setlength{\tabcolsep}{3pt}
\begin{tabular}{l c ccc}
\toprule
& & \multicolumn{3}{c}{\textbf{MAE}$\downarrow$} \\
\cmidrule(lr){3-5}
\textbf{Method} & \textbf{Causal} & PnP & WashLett. & WashFruit \\
\midrule
\grp{5}{Zero-shot VLM prompting} \\
GVL~\cite{ma2024visionlanguagemodelsincontext} & \xmark & 14.4 & 16.2 & \second{12.7} \\
ROVER~\cite{schroeder2025roverrecursivereasoningvideos} & \cmark & 13.7 & 31.0 & 15.1 \\
LLM-as-judge & \cmark & \second{11.2} & \second{14.1} & 13.9 \\
\midrule
\grp{5}{Trained progress / reward models} \\
Robometer~\cite{liang2026robometerscalinggeneralpurposerobotic} & \cmark & 28.9 & 26.1 & 29.5 \\
R2VLM-SFT~\cite{zhang2026recurrentreasoningvisionlanguagemodels} & \cmark & 19.2 & 20.9 & 37.1 \\
R2VLM-RL~\cite{zhang2026recurrentreasoningvisionlanguagemodels} & \cmark & 23.9 & 24.0 & 34.3 \\
SOLE-R1~\cite{schroeder2026soler1videolanguagereasoningsole} & \cmark & 16.2 & 17.0 & 21.9 \\
ARS~\cite{hu2026arsagenticrewardrobot} & \cmark & 12.7 & 18.6 & 16.1 \\
\midrule
\oursrow \oursname{\textbf{\ape (Ours)}} & \cmark & \best{9.2} & \best{8.6} & \best{10.2} \\
\bottomrule
\end{tabular}
\end{table}

  \end{minipage}%

\end{table*}

We evaluate APE on the applications introduced in Sec.~\ref{sec:applications}. Specifically, we examine (i) failure detection and recovery (Sec.~\ref{sec:exp_detection}) and (ii) offline reinforcement learning, where APE's progress estimates weight a policy's own rollouts for training (Sec.~\ref{sec:exp_policy}). We then analyze the accuracy of the progress estimates and the contribution of each component (Sec.~\ref{sec:exp_ablation}).

\paragraph{Implementation details.}
We use GR00T N1.5~\cite{nvidia2025gr00tn1openfoundation} (multitask checkpoint-120000)
as the base policy and evaluate on RoboCasa365~\cite{nasiriany2026robocasa365largescalesimulationframework}, mainly on \texttt{PickPlaceCounterToCabinet} (PnP) and \texttt{ArrangeTea} (AT), with a fixed policy seed and no perturbation. Observations come from two fixed exocentric cameras and a wrist camera at 20\,fps. GCT is queried every 10 frames and OCT every 8 frames (16 for composite tasks), while Ego-Centric Verification is queried only on demand. We set $h=4$ and $w=30$. APE and the prompting-based baselines use GPT-6.1 Sol.

For failure detection, a sharp regression is flagged when the GCT progress falls at least 25 points below its maximum within the current grasp attempt, or when OCT reports the object back in its initial state after it has been lifted.

\subsection{Failure Detection and Recovery}
\label{sec:exp_detection}
We evaluate whether APE's structured progress states support failure detection and recovery.

\paragraph{Baselines.}
Our large language model (LLM) baseline, LLM-as-judge, raises an alarm when its estimated progress drops sharply from its running maximum and assigns a failure type and re-entry point.
VLA-Corrector~\cite{song2026vla} raises an alarm when a learned verifier's risk estimate stays high and re-prompts the policy for the estimated manipulation stage. ACRO~\cite{lee2026acroactorcriticrolloutorchestration} flags at-risk rollouts with a learned critic and rewinds execution. We retrain both for each task on about 100 GR00T N1.5 rollouts.
CycleVLA~\cite{ma2026cyclevlaproactiveselfcorrectingvisionlanguageaction} anticipates failures and backtracks to an earlier subtask with minimum Bayes risk decoding. CaM~\cite{zhou2025codeasmonitorconstraintawarevisualprogramming} raises an alarm when a generated spatio-temporal constraint is violated. HarnessPAI~\cite{wang2026harnesspaievolvingharnessphysical} evolves an executable harness around the policy, whose stop condition serves as the alarm and whose program performs recovery.
ACRO does not predict failure types, so we evaluate it only on When, and CaM is evaluated only on detection.

\paragraph{Failure detection.}
We match each simulator-labeled failure to the first unmatched alarm within $[-10, +60]$ frames of its onset. We report F1 for three criteria, namely \textit{When} (the alarm matches a failure), \textit{Why} (it also predicts the correct failure type), and \textit{Where} (it also predicts the correct re-entry point), with precision computed over all alarms and recall over all labeled failures.

As shown in Table~\ref{tab:detection}, APE achieves the highest When F1 on both tasks. On 70 PnP rollouts with 153 labeled failures, it reaches 82.6, compared with 77.4 for the strongest baseline, VLA-Corrector.
The gains are most pronounced in diagnosing failures. On PnP, APE achieves Why and Where F1 scores of 71.1 and 67.1, compared with 42.6 and 40.7 for the strongest baseline, LLM-as-judge. Notably, VLA-Corrector reaches a When F1 of 77.4, close to that of APE, but much lower Why and Where F1 scores of 30.2 and 29.6, whereas APE keeps both above 67. APE also improves failure diagnosis over LLM-as-judge using the same underlying VLM. On the more challenging AT task, APE again achieves the highest F1 on all three criteria (37.5, 31.3, and 31.3), surpassing VLA-Corrector (23.2, 18.9, and 18.9). These results demonstrate that the structured progress state captures not only when a failure occurs but also why it occurred and where execution should resume.

\paragraph{Failure recovery.}
Each method intervenes once at its own first alarm. The rollout before the intervention is replayed exactly, and GR00T N1.5 afterwards uses the same policy noise as in the original rollout, so GR00T N1.5 alone corresponds to the original rollout. We report the end-to-end task success rate (SR) and its paired change over GR00T N1.5 alone, on 70 PnP rollouts and on 20 AT rollouts with 2 seeds each.

As shown in Table~\ref{tab:recovery}, APE achieves the highest SR on both tasks. On PnP, it raises the SR of GR00T N1.5 from 24.3\% to 41.4\% (+17.1\,pp), about three times the gain of the strongest baseline, CycleVLA (+5.7\,pp). On AT, where GR00T N1.5 alone never completes the task, APE reaches 15.0\%, double that of VLA-Corrector (7.5\%). Because the rollout before each intervention is replayed exactly and the policy noise is shared afterwards, these differences are attributable to the interventions alone. Moreover, detection accuracy alone does not explain recovery. ACRO and VLA-Corrector yield the same gain on PnP (+4.3\,pp) despite their large difference in When F1 (35.3 vs.\ 77.4), whereas APE, which also identifies the failure type and failed subtask, yields the largest gain. The baselines intervene as well but recover far less often, which highlights that identifying when, why, and where execution failed is essential for effective recovery.

\subsection{Application to Offline Reinforcement Learning}
\label{sec:exp_policy}
To test whether APE's progress estimates provide a useful learning signal for policy improvement, we apply them to offline reinforcement learning with AWR (Sec.~\ref{sec:applications}).
\paragraph{Protocol.}
We fine-tune a pretrained policy on its own rollouts, weighting each action chunk by the progress it achieves. The advantage of the chunk starting at step $t$ is its gain in task progress (Eq.~\ref{eq:task_progress}) rescaled to $[-1, 1]$, $A_t = (P_{t+H} - P_t)/100$, and the flow-matching loss of each chunk is weighted by the reward-aligned behavior cloning (RA-BC) weight~\cite{chen2026sarmstageawarerewardmodeling}:
\begin{equation*}
w(A_t) =
\begin{cases}
1, & A_t > \kappa, \\
\operatorname{clip}\!\left(\frac{A_t - \mu + 2\sigma}{4\sigma},\, 0,\, 1\right), & 0 \le A_t \le \kappa, \\
0, & A_t < 0,
\end{cases}
\end{equation*}
where $\mu$ and $\sigma$ are the mean and standard deviation of $A_t$ over the training data and $\kappa = 0.01$.
We compare APE-guided AWR with two baselines: standard behavior cloning (BC), which weights all chunks equally, and AWR guided by Robometer-4B~\cite{liang2026robometerscalinggeneralpurposerobotic}, which replaces APE's progress estimates with those of Robometer-4B. All conditions use the same rollouts and training configuration and differ only in the per-chunk sample weights.
\paragraph{Experimental setup.}
We fine-tune GR00T N1.5~\cite{nvidia2025gr00tn1openfoundation} with an action chunk of $H=16$ steps. We train for 20k steps with a batch size of 64 and a learning rate of $3\times10^{-5}$, using a cosine schedule with 5\% warmup. In simulation, we use the PnP task in RoboCasa365. All policies start from the pretrained GR00T N1.5 checkpoint released by RoboCasa365, which also serves as the base policy, and are fine-tuned on the same 108 rollouts collected by its multitask policy. We evaluate task success on the same 200 scenes. For real-world experiments, we use a Franka Emika Panda arm equipped with a Robotiq 2F-85 parallel-jaw gripper. We evaluate each baseline on pick-and-place with two target objects, conducting 30 trials per object.
\paragraph{Results.}
As shown in Table~\ref{tab:policy_learning}, APE-guided AWR achieves the highest task success rates in both simulation and the real world. On RoboCasa365, it reaches 69.0\%, compared with 59.5\% for BC and 63.5\% for Robometer-guided AWR, improving the base policy (50.5\%) by 18.5\,pp. On the real robot, APE-guided AWR achieves an average success rate of 40.0\%, compared with 26.7\% for BC. In contrast, Robometer-guided AWR does not improve over BC on the real robot. Notably, APE outperforms Robometer, which is trained on large-scale robot trajectories, without any training on robot progress data. These results suggest that more accurate progress estimates translate into more informative policy learning.
\subsection{Analysis}
\label{sec:exp_ablation}

\paragraph{Progress estimation accuracy.}
\label{sec:exp_progress}
We compute ground-truth (GT) progress on a 0--100 scale from simulator states. Within each subtask, key events (\eg, grasp, lift, release, and settle) are assigned progress values given by their average timing in successful demonstrations, and progress between them is interpolated from the gripper-to-object distance during approach and the object-to-goal distance during transport.
We report the mean absolute error (MAE) between estimated and GT progress. Since GT progress decreases when an object is dropped or a previously completed subtask is undone, MAE also measures whether the estimator reflects these regressions.
We compare \sname with both zero-shot VLM prompting baselines and trained progress or reward models, detailed in the Appendix.

Table~\ref{tab:progress_estimation} shows that \sname{} provides the most accurate progress estimates. APE achieves the lowest MAE on all three tasks (9.2, 8.6, and 10.2 on PnP, WashLett., and WashFruit), compared with 11.2, 14.1, and 12.7 for the strongest baselines. APE is also the most consistent across tasks, with MAEs within 8.6--10.2, whereas several baselines vary widely (\eg, 13.7--31.0 for ROVER and 19.2--37.1 for R2VLM-SFT). Notably, APE outperforms trained progress and reward models, which yield PnP MAEs of 12.7--28.9, without any task-specific training. APE also outperforms GVL, which observes the entire rollout, while estimating progress causally. APE achieves these gains over the zero-shot prompting baselines using the same underlying VLM. These results show that grounding progress in observed object states and verified engagement yields more accurate estimates than reasoning over the scene as a whole.

\paragraph{Progress components.}
Table~\ref{tab:ablation_components} shows that each component contributes to accurate progress estimation, with the MAE averaged over PnP, WashLett., and WashFruit. GCT and OCT alone yield MAEs of 15.1 and 20.5, respectively. OCT alone yields the largest error and provides only coarse progress intervals. When combined with GCT, these intervals constrain its continuous estimate. Clipping GCT's estimate into the OCT-derived interval reduces the MAE to 11.0, and refining the interval with Ego-Centric Verification further reduces it to 9.7, the lowest error among all variants. Overall, the full model reduces the error of GCT alone by about 36\%, showing that the perspectives play complementary rather than redundant roles.

\begin{table}[!htbp]
  \begin{minipage}[t]{\columnwidth}
    \renewenvironment{table}[1][]{}{}%
    \begin{table}[t]
\centering
\caption{\textbf{Ablation of progress components.} Progress MAE averaged over the three RoboCasa365 tasks in Table~\ref{tab:progress_estimation} (PnP, WashLett., and WashFruit).}
\label{tab:ablation_components}
\setlength{\tabcolsep}{6pt}
\begin{tabular}{ccc c}
\toprule
GCT & OCT & Ego & MAE$\downarrow$ \\
\midrule
\cmark & & & 15.1 \\
& \cmark & & 20.5 \\
\cmark & \cmark & & \second{11.0} \\
\oursrow \cmark & \cmark & \cmark & \best{9.7} \\
\bottomrule
\end{tabular}
\end{table}

  \end{minipage}%

\end{table}
\begin{table}[!htbp]
  \begin{minipage}[t]{\columnwidth}
    \renewenvironment{table}[1][]{}{}%
    \begin{table}[t]
\centering
\caption{\textbf{Ablation of failure-detection evidence.} Detection F1 ($\times$100) on PnP when each source of evidence is removed or used alone.}
\label{tab:ablation_detection}
\setlength{\tabcolsep}{4pt}
\begin{tabular}{l ccc}
\toprule
\textbf{Evidence} & When$\uparrow$ & Why$\uparrow$ & Where$\uparrow$ \\
\midrule
w/o GCT & 79.0 & \second{70.6} & \best{67.1} \\
w/o OCT & \second{82.0} & 60.7 & 60.0 \\
w/o Ego (holding) & 74.5 & 56.7 & 54.8 \\
w/o Finger gap & 47.3 & 33.0 & 31.2 \\
\midrule
GCT only & 39.0 & 14.0 & 14.0 \\
OCT only & 7.0 & 4.7 & 4.7 \\
Ego + Finger gap only & 78.6 & 60.7 & 60.0 \\
\midrule
\oursrow \oursname{Full} & \best{82.6} & \best{71.1} & \best{67.1} \\
\bottomrule
\end{tabular}
\end{table}%
  \end{minipage}%

\end{table}

\paragraph{Failure detection evidence.}

As shown in Table~\ref{tab:ablation_detection}, removing any source of evidence lowers the When F1. Removing the finger gap causes the largest drop (82.6 to 47.3), consistent with its role in identifying empty grasps when the fingers close without an object (Fig.~\ref{fig:failure_det}, left). Removing OCT reduces the Why and Where F1 from 71.1 and 67.1 to 60.7 and 60.0 while leaving the When F1 almost unchanged (82.0), indicating that object-state evidence mainly supports diagnosis rather than detection. Conversely, Ego-Centric Verification and the finger gap alone already reach a When F1 of 78.6, and adding GCT and OCT raises the Why F1 from 60.7 to 71.1. Variants that rely on a single source or a subset of sources all fall short of the full model (\eg, 39.0 When F1 for GCT only and 7.0 for OCT only), confirming that the complementary perspectives must be combined.

\section{Conclusion}
We present APE, a training-free agentic framework that extends task progress estimation from a single scalar to a structured progress state capturing the progress of each subtask together with the timing (When), type (Why), and re-entry point (Where) of execution failures. 
Built on the insight that progress should be verified through the physical effects of robot motion, APE coordinates gripper-centric, object-centric, and egocentric evidence through constraint-based fusion, grounding both progress and diagnosis in the same evidence.
Across RoboCasa365 tasks, APE diagnoses failures more reliably than existing monitors, achieves the highest recovery success, and provides more accurate progress estimates than both zero-shot VLM prompting and trained progress models. Furthermore, APE's progress serves as a value function for offline reinforcement learning, improving task success in simulation and on a real robot. These results highlight that progress grounded in verified physical effects supports not only monitoring execution and recovering from failures, but also improving the policy itself.

\setcounter{dbltopnumber}{2} % Restore the default for the remaining pages.
\section*{LLM Usage Statement}
We used LLM-based tools (Claude, Anthropic) only in an assistive capacity, that is, to edit or refine content produced by the authors. This covers the text (expressing our own ideas in natural, fluent English and reorganizing the prose), the discussion of related work and citations, the code and implementation, the design and analysis of experiments, the figures, data preparation, and the articulation of our research ideas and claims. In every case, the underlying content originated from the authors, who reviewed and verified all LLM-assisted material and take full responsibility for the content of this paper. Separately, a VLM is a component of the proposed method itself, as described in Sec.~\ref{sec:experiments}.

{
    \small
    \bibliographystyle{ieeenat_fullname}
    \bibliography{bib/main}
}

\input{section/X_suppl}

\end{document}